\documentclass[11pt,letterpaper]{article}

\usepackage[utf8]{inputenc}
\usepackage[T1]{fontenc}
\usepackage{lmodern}
\usepackage{microtype}
\usepackage[margin=1in]{geometry}
\usepackage{graphicx}
\usepackage{booktabs}
\usepackage{array}
\usepackage{float}
\usepackage{flafter}
\usepackage{placeins}
\usepackage[hyphens]{url}
\usepackage[hidelinks,unicode]{hyperref}

\newcommand{\papertitle}{QuantCrew: Multi-Agent Replication and Claim Verification in Quantitative Finance}
\newcommand{\firstauthor}{Deying Song}
\newcommand{\secondauthor}{Xueying Ding}

\title{\papertitle}
\author{
  \firstauthor \\ \small Carnegie Mellon University \\ \small Pittsburgh, PA, USA
  \and
  \secondauthor \\ \small Carnegie Mellon University \\ \small Pittsburgh, PA, USA
}
\date{}
\hypersetup{pdftitle={\papertitle},pdfauthor={\firstauthor, \secondauthor}}

\newfloat{infobox}{!htbp}{lob}
\floatname{infobox}{Box}
\newcommand{\keywords}[1]{\begingroup
  \def\and{\unskip,\space}\par
  \smallskip\noindent\textbf{Keywords.} #1\par
  \endgroup
}
\newcommand{\doi}[1]{\href{https://doi.org/\detokenize{#1}}{doi:~\nolinkurl{#1}}}

\begin{document}
\maketitle

\begin{abstract}
Empirical claims in data-intensive science frequently weaken under replication,
carrying asymmetric costs when false positives misdirect downstream decisions,
yet large language model agents prioritize task completion over evidentiary reliability.
On time-indexed data, underspecified methods, temporal leakage, omitted domain frictions,
and mismatched dataset scopes let error-free scripts yield invalid verdicts.
The challenge is particularly exemplified in quantitative finance.
In this work, we build QuantCrew, a three-role agentic system with role-specific skills,
inter-agent gates, and finance-specific safeguards for auditable paper-to-code
replication of published quantitative-finance studies.
On QPaperBench, our five-study benchmark spanning online portfolio selection,
factor asset pricing, and stock-movement prediction with alternative data,
QuantCrew reconstructs primary results, 
surfaces empirical failures, and withholds unsupported verdicts
whenever sample dates, protocols, or data scopes diverge.
On Cover's Universal Portfolios, workflow ablations and a single-agent baseline
show that reliable replication depends on independent role separation,
bidirectional protocol clarification, runtime-feedback repair, explicit
safeguards, and sufficient compute and reasoning headroom.
Together, these results show that role-separated verification makes AI-assisted
empirical research more reliable and auditable, informing the design of
multi-agent systems for data-science automation.

\end{abstract}

\section{Introduction}
\label{sec:intro}

Empirical claims in data-intensive science frequently weaken under replication,
multiple-testing correction, or post-publication evaluation, carrying
asymmetric costs. In quantitative finance, where many return predictors fail
re-estimation~\cite{harvey2016crosssection,hou2020replicating,jensen2023replication,mclean2016academic},
inconclusive checks waste compute and analyst time, whereas false positives
misdirect modeling or capital
allocation~\cite{bailey2017probability,bailey2014deflated,white2000reality}. We
study \emph{paper-to-code empirical replication and claim verification}: given
a published paper and a pinned dataset (equity panel, price-relative matrix, or
text-and-price sequence), an agent must deliver executable code, audited
outputs, scope-matched verdicts, and an inspectable provenance record.

Large language models (LLMs) and multi-agent systems automate parts of this
process, yet leave evidentiary reliability unresolved. General multi-agent
orchestrators coordinate roles, tool calls, and stateful
control~\cite{wu2024autogen}, but judge success by task completion rather than
verifiable analysis or provenance. Scientific assistants synthesize literature
and generate runnable scripts~\cite{lu2026aiscientist,skarlinski2024paperqa2},
yet omit source-grounded rules and independent test oracles. Financial agent
platforms connect LLMs to market feeds~\cite{yang2024finrobot}, yet audits
reveal lookahead leakage, survivorship bias, omitted trading frictions, and
unverified narratives~\cite{kong2026financebias,zhang2026forecastingreview}. On
time-indexed data, an error-free script can still violate a paper's
specification or leak future information.

Three difficulties explain why fluent completion falls short for replication.
First, underspecified methods scatter asset universes, signal rules,
information sets, portfolio construction, rebalancing, costs, and
hyperparameters across prose, tables, and appendices, so silently inventing one
omitted choice can alter results~\cite{gu2020empirical,pineau2021improving}.
Second, temporal and economic validity demands point-in-time information
sets, chronological splits, and transaction-cost accounting; without explicit
tests, lookahead or survivorship bias inflates
performance~\cite{brown1992survivorship,carpenter1999survivorship,gu2020empirical,mclean2016academic}.
Third, divergent designs and dataset scopes
span factor pricing, online portfolio selection, and text-and-price
prediction~\cite{jensen2023replication,pineau2021improving}, requiring agents
to withhold unverified verdicts rather than bridge missing data or
specifications~\cite{pineau2021improving,white2000reality}.

Prior work established that LLM agents retrieve passages, generate code, and
coordinate specialized roles under open-ended completion
criteria~\cite{lu2026aiscientist,skarlinski2024paperqa2,wu2024autogen}, leaving
open whether an agentic data-science system can reconstruct heterogeneous
designs on pinned datasets, verify code against independent source-derived and
lookahead oracles, and withhold unmatched claim verdicts while logging
auditable provenance and resource costs.

We address this gap with three contributions:
\begin{itemize}
  \item We build \textbf{QuantCrew}, a three-role agentic system 
  equipped with role-specific skills, inter-agent gates, 
  and finance-specific safeguards 
  for auditable paper-to-code replication across published quantitative-finance studies
  (Secs.~\ref{sec:agentic-design}, \ref{sec:universal-portfolios-example}, \ref{sec:cross-paper-results}).
  \item We construct \textbf{QPaperBench}, a benchmark of five published studies 
  spanning online portfolio selection, factor asset pricing, 
  and stock-movement prediction with alternative data, 
  using hierarchical rubric scoring across 531 PhD-reviewed leaf criteria
  (Sec.~\ref{sec:evaluation}).
  \item Through \textbf{workflow ablations}, we show that end-to-end replication depends on 
  independent role separation with bidirectional protocol clarification, 
  executable acceptance checks, and runtime-feedback-guided iterative repair 
  with sufficient compute headroom (Sec.~\ref{sec:workflow-comparisons}).
\end{itemize}

\section{Related Work}
\label{sec:related-work}

\paragraph{\textnormal{\textbf{Multi-agent LLM orchestration.}}}
AutoGen~\cite{wu2024autogen}, MetaGPT~\cite{hong2024metagpt},
ChatDev~\cite{qian2024chatdev}, and LangGraph~\cite{langchain2026langgraph}
established conversational coordination, role-specific procedures, staged
coding, and stateful graph control. Subsequently, researchers trained
collaboration policies with multi-agent reinforcement
learning~\cite{liu2026magrpo}, co-evolved orchestration graphs and prompts
from execution traces~\cite{dang2025evolving,li2026hera}, and surveyed the
shift from single-tool calls to multi-tool
orchestration~\cite{xu2026tooluse}. Empirical benchmarks further show that
reliability depends on agent diversity~\cite{yang2026agentscaling}, handoff
traceability~\cite{barrak2025traceability}, and prompt perspective
boundaries~\cite{sun2026perspectivegap}. Similarly, domain orchestrators
apply role separation to deliberation-first research
(DOVA)~\cite{shen2026dova}, recursive web search
(WebSwarm)~\cite{song2026webswarm}, incident-response
control~\cite{drammeh2025myantfarm}, and smart-home edge coordination
(HearthNet)~\cite{zhan2026hearthnet}. However, these systems couple code
generation with empirical validation. In contrast, QuantCrew separates
paper reading (QuantReader), coding (QuantCoder), and independent testing
(QuantBench), passing locked records across stages under bounded feedback
and sandboxed execution.

\paragraph{\textnormal{\textbf{LLMs for scientific literature, discovery,
and replication.}}}
Retrieval-augmented agents advance literature synthesis, citation-grounded
question answering, and contradiction detection over scientific
corpora~\cite{asai2026openscholar,skarlinski2024paperqa2}, yet they stop at
text without executing empirical analyses on raw data. Conversely,
autonomous discovery systems span hypothesis generation, coding, and
laboratory workflows~\cite{ghareeb2026robin,lu2026aiscientist}, but they
pursue open-ended ideation rather than faithful replication of a fixed
study. For scientific coding, SciCode~\cite{tian2024scicode} exposes the
gap between reasoning and runnable code, while Bayesian adversarial
agents jointly refine programs and tests~\cite{zeng2026bayesianlcp}. Most
closely, PaperBench~\cite{starace2025replication} grades machine learning
paper reproduction with hierarchical rubrics, yet it omits temporal-leakage
probes and scope-matched abstention when local data differ from published
samples. Accordingly, QuantCrew grounds specifications in direct quotes,
builds acceptance tests before coding, and leaves unmatched claims
unevaluated, while QPaperBench grades reproduction fidelity and audit
records.

\paragraph{\textnormal{\textbf{Agentic AI and empirical validity in
quantitative finance.}}}
Open toolkits such as FinGPT~\cite{yang2023fingpt},
FinNLP~\cite{ai4finance2024finnlp}, and
FinRobot~\cite{yang2024finrobot,zhou2024finrobotequity} supply
domain-adapted language models, market feeds, and equity-valuation
routines. Building on these resources, recent multi-agent systems split
downstream investment tasks across trading
teams~\cite{miyazaki2026expertteams}, portfolio
screening~\cite{caner2026agenticscreening}, autonomous factor
investing~\cite{huang2026factorinvesting}, and commodity-ETF
construction~\cite{wang2026macroeconomists}, while related agents evolve
trading rules (MadEvolve)~\cite{kvasiuk2026madevolve}, adapt cryptocurrency
trading~\cite{singhi2025bitcoin}, and simulate fiscal policy
(TaxAgent)~\cite{wang2025taxagent}. However, market simulations show that
LLM traders can trigger speculation and endogenous
instability~\cite{saxena2026machinespirits}, and recent audits document
lookahead leakage, survivorship bias, omitted trading frictions, misaligned
objectives, and narrative overconfidence~\cite{kong2026financebias,zhang2026forecastingreview}.
Rather than generating trading signals,
QuantCrew verifies published studies by enforcing time cutoffs,
future-observation lookahead probes, drifted-holding transaction costs,
and scope-checked claim ledgers.

\section{Agentic System Design}
\label{sec:agentic-design}

\begin{figure}[!htbp]
  \centering
  \includegraphics[width=0.8\linewidth,trim=0 8bp 0 9bp,clip]{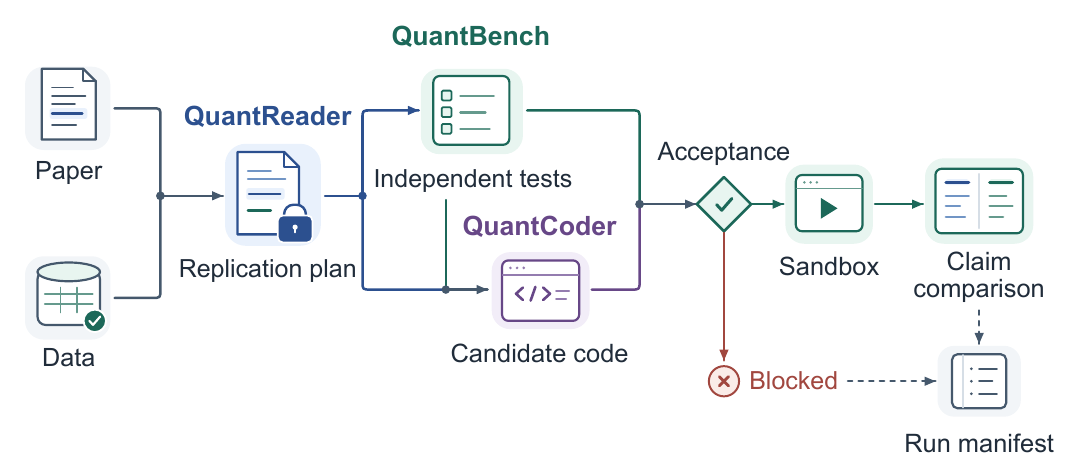}
  \caption{QuantCrew's replication workflow, from source-grounded planning
  and independent tests to sandboxed execution and claim comparison.}
  \label{fig:quantcrew-workflow}
\end{figure}

\paragraph{\textnormal{\textbf{Multi-agent workflow, roles, and skills.}}}
Each QuantCrew run takes two inputs (a published
quantitative-finance study and a pinned empirical dataset) and produces
executable code, isolated empirical results, a scope-matched claim ledger, and
a verifiable provenance record (Fig.~\ref{fig:quantcrew-workflow}). We adopt a
multi-agent workflow because a single conversational controller that shares
context across reading, coding, and testing risks silent specification drift,
self-grading bias, and target leakage toward published
metrics~\cite{kong2026financebias}; isolating roles enforces adversarial
independence and traceable
handoffs~\cite{barrak2025traceability,sun2026perspectivegap,yang2026agentscaling}.
Furthermore, replicating a published study requires three separate decisions:
what the paper specifies, how to code it, and whether the results verify its
claims. Merging any two roles weakens independent checking, whereas adding more
roles splits context without creating a new independent check.

Specifically, \textbf{QuantReader} ingests the study, links
method specifications, equations, validity red flags, and claims to direct
quotes from the paper, clarifies ambiguities in the paper, and finalizes the
agreed specification and experiment plan.
\textbf{QuantCoder} proposes disclosed choices for omitted
implementation details before finalizing the specification, drafts a modular
implementation plan, codes each component strictly within its declared
specification, performs structured self-reviews, and revises code from
independent test feedback.
\textbf{QuantBench} selects the local dataset, independently reviews
protocol choices and Reader clarifications, authors source-derived acceptance
tests \emph{before} coding begins, audits candidate code, executes isolated
experiments, verifies temporal and accounting invariants, and compares
claims.
Instead of adding extra agents, we organize intra-role sub-tasks as routed
task and domain skills paired with role instructions (Box~\ref{box:agent-skills}).

\begin{infobox}
  \centering
  \begingroup
  \setlength{\fboxsep}{4pt}
  \noindent\fbox{\begin{minipage}{\dimexpr\linewidth-2\fboxsep-2\fboxrule\relax}
    \small
    \raggedright
    \setlength{\parindent}{0pt}
    {\scriptsize
    \textbf{Reader.}\enspace
    \path{local_paper_selection}, \path{pdf_acquisition}, \path{paper_analysis},
    \path{question_identifier}, \path{methodology_extractor}, \path{empirical_spec_parser},
    \path{criticizer}, \path{method_spec_extraction}, \path{target_table_extraction},
    \path{red_flag_scan}, \path{source_visual}, \path{replication_contract},
    \path{paper_experiment_plan}, \path{experiment_claim_binding}.\\[2pt]
    \textbf{Coder.}\enspace
    \path{consult_reader}, \path{protocol_resolution}, \path{implementation_planning},
    \path{code_generation}, \path{coder_self_review}, \path{validation_repair},
    \path{performance_repair}.\\[2pt]
    \textbf{Bench.}\enspace
    \path{local_data_selection}, \path{implementation_validation},
    \path{implementation_validation_candidate}, \path{bench_evaluate},
    \path{coder_artifact_execution}, \path{factor_regression}, \path{ops}, \path{text_price},
    \path{strategy_evaluator}, \path{robustness_auditor}, \path{benchmark_interpretation},
    \path{claims_vs_results_analyzer}, \path{paper_experiment_coverage}.\par}
  \end{minipage}}
  \endgroup
  \caption{Runtime task and domain skills assigned to each QuantCrew role.}
  \label{box:agent-skills}
\end{infobox}

\paragraph{\textnormal{\textbf{Orchestration, inter-agent gates, and bounded feedback.}}}
A central controller~\cite{langchain2026langgraph} runs the stages in a fixed
order and passes locked, structured records between agents rather than
open-ended chat. First, if the extracted method is incomplete or uncertain, the
controller runs one follow-up pass with Reader to clarify the paper. Second,
when a paper omits implementation details, Coder proposes explicit choices and
tests, and Bench must approve every choice and clarification before Reader
locks the specification; unresolved gaps stop the run
(Fig.~\ref{fig:quantcrew-workflow}, Replication plan). Third, before coding
starts, Bench builds independently verified tests for every required
calculation under fixed revision limits (Fig.~\ref{fig:quantcrew-workflow},
Independent tests). Fourth, during coding, Coder resolves paper or interface
questions with Reader and Bench under strict plan and retry caps
(Fig.~\ref{fig:quantcrew-workflow}, Candidate code and Acceptance). Finally,
if full execution exposes a numerical discrepancy or resource limit, the
controller permits bounded repair passes (Fig.~\ref{fig:quantcrew-workflow},
Sandbox). A run completes only when every required experiment passes;
otherwise, the controller records all unresolved issues and partial findings in
the run manifest (Fig.~\ref{fig:quantcrew-workflow}, Claim comparison, Blocked,
and Run manifest).

\paragraph{\textnormal{\textbf{Finance-specific safeguards.}}}
To prevent lookahead bias, missing trading costs, and invalid comparisons,
QuantBench enforces three finance-specific checks in every run. First, the data
loader applies declared time cutoffs, records the asset universe and sample
dates, and hides held-out forecast labels for separate scoring. Second,
QuantBench tests for lookahead by perturbing future observations in a second
run to confirm that earlier decisions stay unchanged, and for portfolio
strategies it recomputes turnover from market-drifted holdings to verify gross
returns, costs, and net wealth. Finally, before comparing against a published
number, QuantBench checks that the sample, method, and metric match; it marks
approximate matches as proxies and leaves unmatched claims unevaluated.

\section{Evaluation Framework}
\label{sec:evaluation}

\begin{figure}[!hbp]
  \centering
  \begin{minipage}[t]{0.56\linewidth}
    \centering
    {\footnotesize\textbf{(a) Rubric structure}\par}
    \smallskip
    \includegraphics[width=\linewidth]{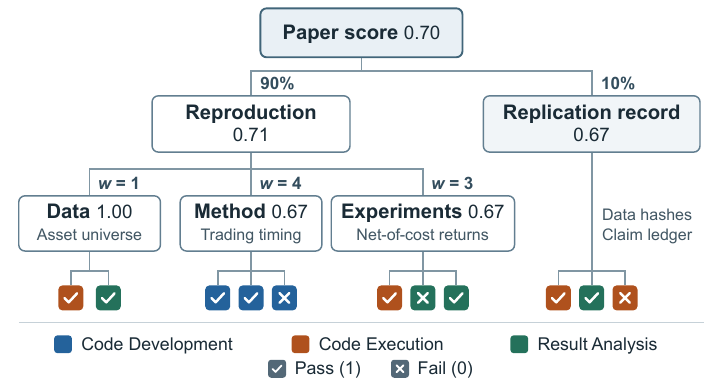}
  \end{minipage}\hfill
  \begin{minipage}[t]{0.42\linewidth}
    \centering\footnotesize
    \textbf{(b) QPaperBench rubrics}\par\smallskip
    \setlength{\tabcolsep}{1pt}
    \renewcommand{\arraystretch}{1.18}
    \begin{tabular*}{\linewidth}{@{\extracolsep{\fill}}lrrr@{}}
      \toprule
      Paper & \shortstack[r]{Rubric\\leaves} & \shortstack[r]{Replication\\scenarios}
            & \shortstack[r]{Largest\\share} \\
      \midrule
      StockNet \cite{xu2018stocknet} & 102 & 3 & 45.0\% \\
      FF5 \cite{fama2015fivefactor}      & 101 & 3 & 38.6\% \\
      PAMR \cite{li2012pamr}     & 188 & 4 & 36.0\% \\
      OLMAR \cite{li2012olmar}    &  56 & 2 & 72.0\% \\
      UP \cite{cover1991universal}       &  84 & 4 & 36.0\% \\
      \bottomrule
    \end{tabular*}
  \end{minipage}
  \caption{(a) Illustrative rubric with a 90:10 split between reproduction
  and the replication record. (b) Structure of five current QPaperBench
  rubrics.}
  \label{fig:rubric-schematic}
\end{figure}

\paragraph{\textnormal{\textbf{Hierarchical rubric design and scoring.}}}
To award partial credit and make grading inspectable, we construct
QPaperBench, a benchmark suite of five paper-specific rubrics totaling 531
leaf criteria across online portfolio selection, factor asset pricing, and
stock-movement prediction (Fig.~\ref{fig:rubric-schematic}b). 
We ground each rubric in the original
paper and the authors' lectures or talks, and PhD students review every
criterion before evaluation. Specifically, each rubric decomposes a study's
methods, empirical tests, and audit obligations into binary leaf criteria. For
each completed run, a post-run LLM judge (Kimi K3.1 Pro) inspects the source
paper, paper-specific task and judge addenda, and saved run artifacts. The
judge scores each leaf $u$ as met ($s(u)=1$) or unmet ($s(u)=0$) and records a
written rationale, while we flag judging failures and assign them zero credit.
Formally, for any internal node $v$ with children $C(v)$ and positive sibling
weights $w_u$, we compute the node score as
$s(v)=\sum_{u\in C(v)}w_u s(u)/\sum_{u\in C(v)}w_u$, assigning higher weights
to central empirical results so that the root score summarizes paper-level
replication quality (Fig.~\ref{fig:rubric-schematic}a). Finally, to pinpoint
where a run falls short, we re-aggregate leaf scores across three task
categories: \textbf{Code Development} verifies implementation of the paper's
procedures, \textbf{Code Execution} verifies evidence that required computations
ran, and \textbf{Result Analysis} verifies whether empirical outputs match the
reported findings.

\paragraph{\textnormal{\textbf{Rubric branches, validity controls, and audit
metrics.}}}
The reproduction branch carries 90\% of the root weight and evaluates sample
reconstruction from frozen inputs, method fidelity, and agreement with reported
findings, including documented failures and inconclusive tests. Beyond headline
figures, the rubrics enforce finance-specific temporal and economic controls,
such as future-return perturbation tests for lookahead leakage,
transaction-cost accounting on trades from drifted to target weights to capture
turnover drag, and strictly chronological splits with a held-out test set
excluded from model selection to evaluate out-of-sample predictability.
Further, because exact numerical agreement depends on the nature of the
underlying empirical evidence, we calibrate tolerances to each claim;
conversely, to avoid penalizing runs for speculative extensions beyond the
frozen inputs, we place open questions outside rubric scope. Complementing
reproduction, the replication record branch carries the remaining 10\% weight
and grades dataset identity, execution logs, claim-to-output links, and
disclosed implementation choices. Finally, to make replication accuracy
interpretable relative to computational cost, we report finance-specific and
general code validation checks, workflow token usage, and model call counts
alongside rubric scores.

\section{Experiments}
\label{sec:experiment}

\subsection{End-to-end Workflow Example}
\label{sec:universal-portfolios-example}

\begin{figure}[!htb]
  \centering
  \includegraphics[width=0.8\linewidth]{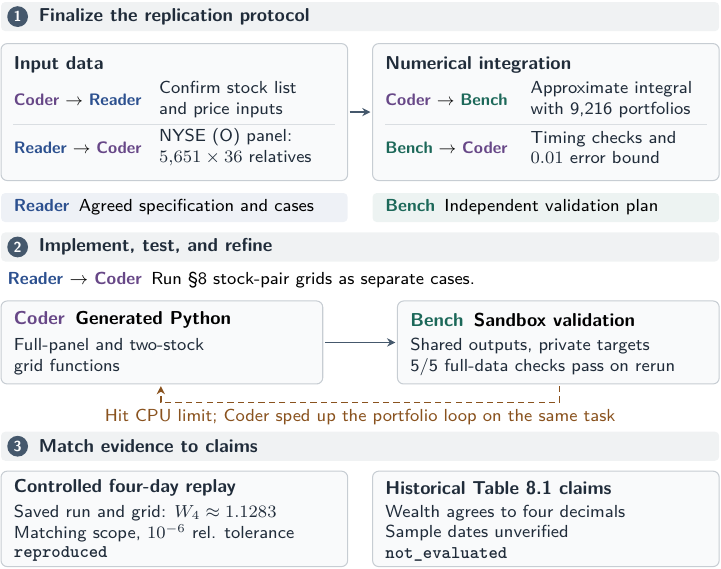}
  \caption{Agent handoffs in the Cover Universal Portfolios run; the dashed
  return arrow traces bounded loop refinement under the CPU budget.}
  \label{fig:universal-portfolios-workflow}
\end{figure}

To illustrate QuantCrew across stages, we trace a full replication of Cover's
Universal Portfolios~\cite{cover1991universal}. In this run, QuantReader
grounds the specification in Eq.~(1.3), Eq.~(8.5), and Table~8.1, QuantCoder
defines a 9,216-portfolio Monte Carlo approximation, and QuantBench prepares an
independent validation plan (Fig.~\ref{fig:universal-portfolios-workflow}).
Through eight targeted Coder--Bench exchanges accelerating the portfolio loop,
QuantCoder delivers the executable Python code, which QuantBench verifies in an
isolated sandbox (Figs.~\ref{fig:universal-portfolios-workflow}
and~\ref{fig:agent-interactions}). On the frictionless 36-stock NYSE~(O) panel,
the strategy reached $27.0552$ times initial wealth, refinements held within the
$0.01$ error bound, and all four two-stock checks matched an independent grid
within $2.24\times10^{-14}$ relative error, passing all 130 component,
execution, data, and audit checks
(Table~\ref{tab:pro-replication-workflow-stats}). Together, these checks
confirm faithful reproduction of Cover's wealth-mixture accounting on the full
panel. Finally, QuantBench returned \emph{reproduced} at $10^{-6}$ tolerance on
the scope-matched four-day replay while deliberately withholding verdicts on
six historical claims with unverified dates, separating verified numerical
execution from unverified scope to prevent false-positive reproductions
(Fig.~\ref{fig:universal-portfolios-workflow}).

\subsection{Replication Outcomes Across Five Studies}
\label{sec:cross-paper-results}

QuantCrew completed five full-system
replications in 186.37 million tokens across 816 calls, passing 869 of 940
finance-specific checks (92.4\%) and all 329 general code checks. 
The unweighted mean of the five study-level scores was
73.48\%: StockNet (85.71\%), Universal Portfolios (79.13\%), OLMAR (77.60\%),
PAMR (67.81\%), and Fama--French (57.16\%)
(Table~\ref{tab:pro-replication-workflow-stats}). 
Across heterogeneous designs on frozen local data, QuantCrew faithfully
reconstructed primary empirical benchmarks while enforcing conservative claim
gating. On zero-cost NYSE~(O), Universal Portfolios matched the published
Iroquois Brands--Kin Ark wealth ($38.6727$ online; $73.6190$ hindsight), PAMR
reached $5.1384\times10^{15}$ against the published $5.14\times10^{15}$, and
OLMAR reached $7.21\times10^{16}$ against the published $3.68\times10^{16}$
under disclosed startup rules. In factor pricing, Fama--French reproduced the
five-factor improvement across 32 portfolios and 606 months, reducing mean
absolute monthly alpha from 0.1774\% to 0.1214\% (published: 0.182\% to
0.103\%). Crucially, QuantBench refused unsupported verdicts, withholding claims across
studies whenever sample dates, protocols, or data scope diverged.

\begin{table}[!ht]
  \centering
  \setlength{\belowcaptionskip}{6pt}
  \caption{Token usage, weighted rubric scores, and validation checks for the
  five replications.}
  \label{tab:pro-replication-workflow-stats}
  \scriptsize
  \setlength{\tabcolsep}{0.85pt}

  \begin{minipage}[t]{0.47\linewidth}
    \textbf{(A) Token usage}\par\smallskip
    \begin{tabular*}{\linewidth}{@{\extracolsep{\fill}}lrrrr@{}}
      \toprule
      Run & \shortstack[r]{Input\\tokens} & \shortstack[r]{Output\\tokens}
        & \shortstack[r]{Total\\tokens} & \shortstack[r]{Model\\calls} \\
      \midrule
      StockNet & 63,293,185 & 1,317,130 & 64,610,315 & 209 \\
      FF5      & 61,364,366 & 1,436,907 & 62,801,273 & 279 \\
      PAMR     & 26,773,850 &   775,227 & 27,549,077 & 104 \\
      OLMAR    & 19,277,423 &   405,895 & 19,683,318 & 136 \\
      UP       & 11,310,700 &   420,144 & 11,730,844 &  88 \\
      \midrule
      \textbf{Total} & 182,019,524 & 4,355,303 & 186,374,827 & 816 \\
      \bottomrule
    \end{tabular*}
  \end{minipage}\hfill
  \begin{minipage}[t]{0.51\linewidth}
    \textbf{(B) Weighted rubric scores (\%)}\par\smallskip
    \begin{tabular*}{\linewidth}{@{\extracolsep{\fill}}lrrrrr@{}}
      \toprule
      Run & Overall & \shortstack[r]{Code\\development}
        & \shortstack[r]{Code\\execution} & \shortstack[r]{Result\\analysis}
        & \shortstack[r]{Replication\\record} \\
      \midrule
      StockNet & 85.71 &  87.7 & 71.8 & 79.1 & 71.8 \\
      FF5      & 57.16 &  72.1 & 45.7 & 36.2 & 57.0 \\
      PAMR     & 67.81 &  71.2 & 78.6 & 70.3 & 53.5 \\
      OLMAR    & 77.60 &  86.7 & 46.4 & 25.5 & 56.0 \\
      UP       & 79.13 & 100.0 & 95.0 & 83.1 & 60.0 \\
      \bottomrule
    \end{tabular*}
  \end{minipage}

  \par\smallskip
  \begin{minipage}[t]{0.514\linewidth}
    \textbf{(C) Finance-specific checks}\par\smallskip
    \begin{tabular*}{\linewidth}{@{\extracolsep{\fill}}lrrrrrr@{}}
      \toprule
      Run & Comp. & Final & Data & Bench & Robust. & Total \\
      \midrule
      StockNet &   51/51 &   9/9 & 14/14 &   12/12 & 0/1 &   86/87 \\
      FF5      & 120/187 & 78/78 & 23/23 &   44/44 & 1/1 & 266/333 \\
      PAMR     & 130/130 & 78/78 &   8/8 &   18/18 & 0/2 & 234/236 \\
      OLMAR    &   96/96 & 34/34 &   1/1 &   20/20 & 2/2 & 153/153 \\
      UP       &   93/93 & 15/15 &   4/4 &   18/18 & 0/1 & 130/131 \\
      \midrule
      \textbf{Total} & 490/557 & 214/214 & 50/50 & 112/112 & 3/7 & 869/940 \\
      \bottomrule
    \end{tabular*}
  \end{minipage}\hfill
  \begin{minipage}[t]{0.466\linewidth}
    \textbf{(D) General code checks}\par\smallskip
    \begin{tabular*}{\linewidth}{@{\extracolsep{\fill}}lrrrrrr@{}}
      \toprule
      Run & Comp. & Final & Data & Bench & Robust. & Total \\
      \midrule
      StockNet & 151 & 39 & 15 & 41 & 2 & 248 \\
      FF5      &   7 &  3 &  8 & -- & 2 &  20 \\
      PAMR     &   8 &  3 & -- & -- & 2 &  13 \\
      OLMAR    &  15 &  4 & -- & -- & 2 &  21 \\
      UP       &  21 &  3 &  1 & -- & 2 &  27 \\
      \midrule
      \textbf{Total} & 202 & 52 & 24 & 41 & 10 & 329 \\
      \bottomrule
    \end{tabular*}
  \end{minipage}

  \par\smallskip
  \begin{minipage}{\linewidth}
    \raggedright
    Panel C shows passed/recorded checks. All checks counted in Panel D passed.
    Comp.\ counts component-level verification tests executed during modular
    code development.
    Final counts individual acceptance checks run on the complete assembled
    implementation.
    Data counts deferred full-dataset validation checks executed after
    assembly.
    Bench counts QuantBench's independent source audits of the generated
    implementation.
    Robust.\ counts post-execution robustness checks (such as cost-sensitivity
    and temporal perturbation audits).
  \end{minipage}
\end{table}

\begin{figure}[!htb]
  \centering
  \includegraphics[width=0.9\linewidth]{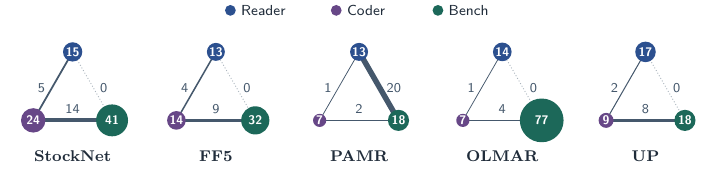}
  \caption{Skill invocations and inter-agent exchanges across the five
  full-system replications. Node area represents
  recorded skill attempts attributed to each role.
  Edge width represents distinct replies exchanged in either direction
  between each role pair.}
  \label{fig:agent-interactions}
\end{figure}

Across the five studies, QuantReader maintained a nearly uniform workload
 because every run executes the same source-extraction
and specification-planning stages, 
whereas QuantCoder activity, QuantBench activity, and inter-agent reply
patterns adapted to each study's dominant verification demand
(Fig.~\ref{fig:agent-interactions}). 
First, implementation and compute
complexity concentrated traffic along the Coder--Bench edge
as agents audited candidate models and refined
executions within fixed compute limits.
Second, verifying monthly portfolio-formation timing and accounting inputs in
Fama--French engaged 32 Bench attempts, 14 Coder attempts, 9 Coder--Bench
replies, and 4 Reader--Coder consultations.
Finally, OLMAR
concentrated activity inside QuantBench, reflecting
protocol-gated verification checks that QuantBench enforced locally whenever
comparator and toy-market specifications were unavailable, avoiding unnecessary
cross-role revision (Fig.~\ref{fig:agent-interactions}).

\FloatBarrier

\subsection{Workflow Ablations and the Single-Agent Baseline}
\label{sec:workflow-comparisons}

\begin{figure}[!htb]
  \centering
  \includegraphics[width=\linewidth]{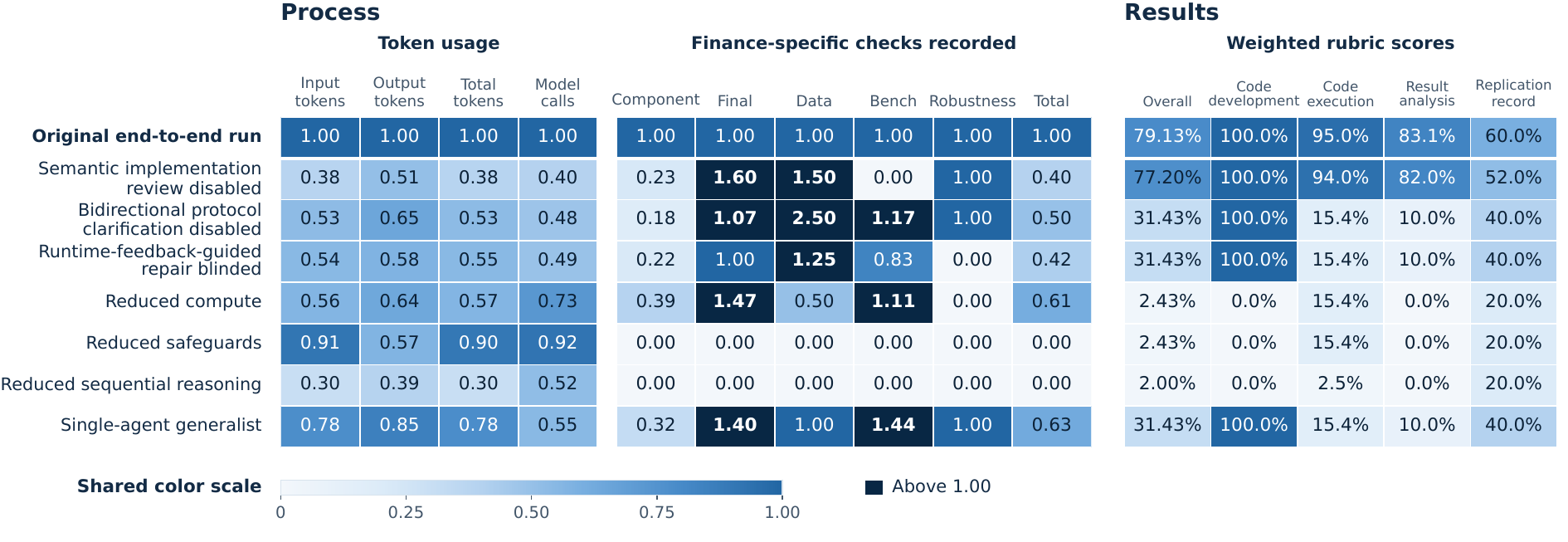}
  \caption{Ablations and the single-agent generalist on Universal Portfolios.
  The process panel reports token usage, model calls, and recorded
  finance-specific check counts relative to the original end-to-end run,
  whereas the results panel reports scores assigned by the same LLM judge.
  Both panels share the same fractional color scale, with dark navy marking
  process ratios above $1.00$.}
  \label{fig:universal-portfolios-ablation-heatmap}
\end{figure}

To measure the contribution of individual workflow components in the replication
experiments, \textbf{we compare six single-factor ablations and a single-agent
generalist baseline against the default QuantCrew system} on Cover's Universal
Portfolios~\cite{cover1991universal}
(Fig.~\ref{fig:universal-portfolios-ablation-heatmap}).
Three ablations perturb inter-agent review and repair. 
Disabling \emph{semantic implementation review}
removes QuantCoder's component reviews and QuantBench's source-code audits. 
Disabling \emph{bidirectional protocol clarification} 
replaces QuantReader follow-up and early QuantBench
critique with source-grounded QuantCoder self-revision. 
\emph{Blinded runtime-feedback-guided repair} withholds
measured runtime and resource diagnostics from QuantCoder across two fixed
revision rounds starting from a shared pre-QuantBench implementation. 
Three additional ablations tighten resource, safeguard, and reasoning budgets.
\emph{Reduced compute} lowers the cumulative token ceiling from 14 to 10 million. 
\emph{Reduced safeguards} downgrades accounting, lookahead, and
evidence-completeness checks to observational status during paper-case
evaluation. 
\emph{Reduced sequential reasoning} restricts the workflow to one
implementation-plan draft, one validation draft, and one generation attempt per
component. 
Finally, the \emph{single-agent generalist} retains the host tools,
structured task instructions, stage output requirements, deterministic checks,
and bounded revisions, but collapses all three roles into one controller with a
single system prompt and shared working state across stages, converting
cross-role reviews into self-review.

Among the four executing variants, disabling semantic implementation review
nearly matched the default system because independent executable checks
remained active (Fig.~\ref{fig:universal-portfolios-ablation-heatmap}, 2nd
row). By contrast, the single-agent generalist used comparable tokens and 44\%
more QuantBench checks yet fell to 31.43\%
(Fig.~\ref{fig:universal-portfolios-ablation-heatmap}, 8th row): without
cross-role review, self-review approved a flawed plan tying all four stock
pairs to an unverifiable historical sample, leaving 7 of 23 cases verified
(15.4\% Code Execution, 10.0\% Result Analysis). Disabling protocol
clarification and blinding runtime-feedback repair also scored 31.43\%
(Fig.~\ref{fig:universal-portfolios-ablation-heatmap}, 3rd and 4th rows):
mismatched routing logic rejected valid variants despite primary-panel
acceptance (0 cases verified), whereas two blinded revision rounds verified
only 3 cases, keeping the replication partial at the host gate. Together, these
runs show that running the main experiment alone cannot complete a replication
when flawed plans or mismatched interfaces block downstream cases.

The three other ablations scored 2.00--2.43\% overall, with 0.0\% in
Code Development and Result Analysis. Each halted at an early gate before
paper-case evaluation (Fig.~\ref{fig:universal-portfolios-ablation-heatmap}, rows 5--7).
Specifically, reduced compute hit the full-data sandbox CPU limit before
exhausting its token budget, reduced safeguards stalled at validation planning
on a rigid comparison interface, and reduced sequential reasoning halted when
QuantBench rejected its sole validation draft for interface violations.
Together, these runs show that cutting compute headroom, relaxing safeguards,
or removing iterative reasoning strips away the margin needed to recover from
early validation and execution failures, halting the workflow before empirical
evaluation begins.

\FloatBarrier

\section{Conclusion}
\label{sec:conclusion}

We addressed empirical replication and claim verification in quantitative finance
by pairing a role-separated multi-agent system with a PhD-reviewed evaluation
suite. In QuantCrew, QuantReader grounded locked specifications in direct paper
quotes, QuantCoder produced modular implementations, and QuantBench enforced
pre-coding acceptance tests, lookahead and transaction-cost checks, and
scope-matched claim gating. Evaluated on QPaperBench across five studies
spanning three finance domains, QuantCrew reconstructed primary empirical
results while withholding unsupported verdicts
whenever sample dates, protocols, or data scopes diverged from published
claims.

Ablations and a single-agent baseline on Cover's Universal
Portfolios~\cite{cover1991universal} isolate what governs reliability:
disabling semantic review preserved nearly full quality; removing role
separation, clarification, or runtime feedback blocked downstream cases; and
cutting compute, safeguards, or iterative reasoning halted runs early.
Multi-agent workflows hence rely on explicit handoff interfaces, executable
tests, and bounded repair, targeting semantic audits selectively.

\section*{AI Use Declaration}

The authors used OpenAI ChatGPT-6.2 Sol and Google Gemini Neon to generate initial drafts of writing, improve grammatical clarity, and check for technical consistency. The authors take full responsibility for the manuscript.

\begingroup
\raggedright
\bibliographystyle{splncs04-pakdd}
\bibliography{references}
\endgroup

\end{document}